\pdfoutput=1
\documentclass[9pt,letterpaper,twocolumn]{extarticle}

\usepackage{llvq-preprint}

\preprinttitle{A JEPA World Model at Two Bits per Weight: Leech Lattice Codes Compound Slower and Plan Better than Scalar GPTQ}
\preprintrunning{A JEPA world model at two bits per weight}
\preprintlabel{PREPRINT \;\textperiodcentered\; DECEMBER 2026 \;\textperiodcentered\; NOT PEER REVIEWED}

\graphicspath{{figures/}{assets/}}

\tikzset{
  every picture/.style={font=\scriptsize\sffamily, color=okInk, node distance=3pt and 8pt},
  box/.style={draw, rounded corners=1.5pt, inner sep=3pt, align=center, minimum height=16pt},
  quant/.style={box, draw=okBlue, fill=okBlue!10, thick},
  keep/.style={box, draw=okGray, dashed},
  flow/.style={-{Stealth[length=4pt]}, semithick},
  note/.style={font=\scriptsize\sffamily\itshape, align=center, text=okGray},
}

\newcommand{\Tetra}{\textsc{Tetra}}

\begin{document}
\titleblock{%
A world model that plans feeds its own predictions back into itself, so a
quantization error made at one step is carried into the next. We quantize the
96 weight matrices of LeWM, an 18-million-parameter JEPA world model, to about
2 bits per weight with three codes of the same rate: scalar GPTQ, and two
codes built on the Leech lattice. Before any correction, we estimate that the
scalar error grows 1.57 times more than the Leech error over a 5-step rollout,
once we adjust for the error on the first step (95\,\% interval 1.22 to 2.09).
A per-row scale correction trained on the rollout brings the two estimated
growths together, though our preregistered test for that came back
inconclusive. The difference in level remains. After the same correction, GPTQ
leaves 2.9 times the added error and 2.4 times the drift of the Leech code
\Tetra{} at step 5.
On the PushT planning task, over 500 episodes and three quantization seeds,
\Tetra{} succeeds 84.5\,\% of the time after correction against 78.9\,\%
for GPTQ at the same rate, a gap of 5.7 points (2.7 to 8.7). Full precision
succeeds 85.8\,\%. Everything runs on one laptop, and each experiment was
preregistered and timestamped before it was measured.}

\section{Introduction}

A JEPA world model encodes an observation into a latent state and predicts the
next latent state from the current one and an action~\citep{lewm2026}. A
planner then searches for actions by rolling the predictor forward several
steps and scoring how close the last state lands to a goal. The model is used
in a loop. A language model is too, but what it feeds back is a discrete
token, and quantized language models are mostly scored with the true text as
context. Here the predictor feeds back a continuous vector, and nothing snaps
it onto a clean value. If the predictor is a little wrong at step 1, step 2
starts from a wrong state and adds its own error on top.

These models are small and are meant to run on robots and other constrained
hardware, which is where compression pays. Recent work quantizes them with
scalar quantizers at 3 to 8 bits and finds that planning breaks first at low
bit widths~\citep{wmquant2026,wmempirical2026,planrecovery2026}. We found no
work that asks whether the shape of the code matters. A scalar quantizer rounds each
weight to a grid on its own. A Leech lattice code rounds a block of 24 weights
at once to the nearest point of the Leech lattice, a very dense
packing~\citep{conway1999sphere,llvq2026}. At the same number of bits it
leaves less error on the weights~\citep{llvq2026}. We ask whether that
error also behaves differently once it is fed back into a rollout.

We answer on LeWM and PushT with four preregistered experiments run on one
laptop. Like most weight quantization papers, we quantize the linear matrices
of the transformer blocks and count bits per quantized
weight~\citep{gptq2023,llvq2026}. Here that is 96 matrices, 81.8\,\% of the
parameters, at about 2 bits per weight. Every arm quantizes the same matrices,
so the codes are compared like for like and our rates can be set beside the
ones others report. What is left, mostly the action path and the projection
heads, stays in 32 bits. In a model this small that remainder weighs a lot,
and the whole model comes to 7.54 bits per parameter
(Table~\ref{tab:arms}).

\begin{figure}[t]
\centering
\includegraphics[width=\columnwidth]{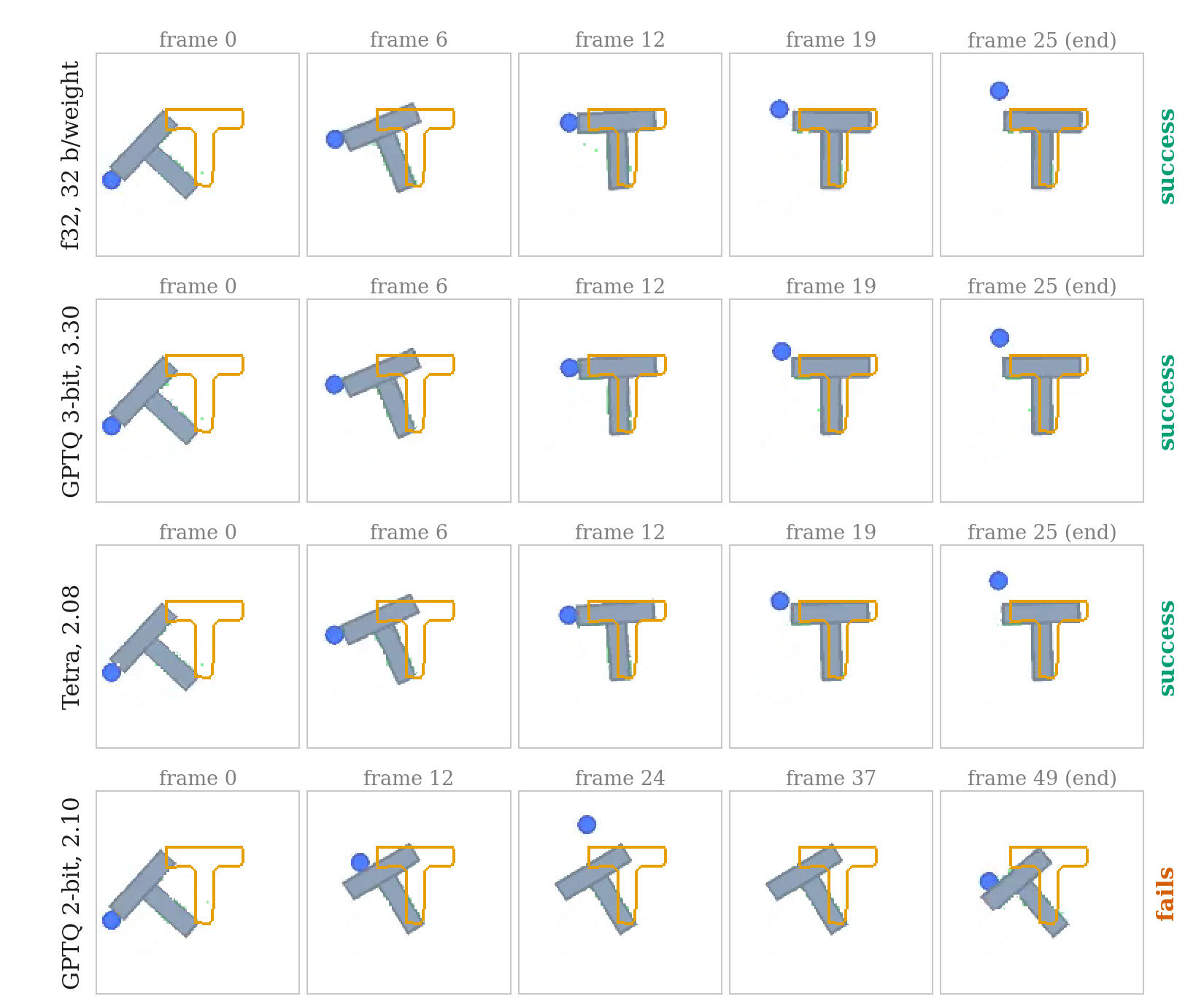}
\caption{One PushT episode, planned by the same world model stored in four
formats. The agent (blue disc) must push the grey T onto the goal (orange
outline). The run stops on success. In this episode \Tetra{} at 2 bits per
weight succeeds, as do the full-precision and 3-bit models, and GPTQ at 2 bits
does not. We picked this episode because the failure is easy to see. The rates
over 500 episodes are in
Figure~\ref{fig:success}.}
\label{fig:frames}
\end{figure}

Before correction, the scalar error grows faster along the rollout. A
correction trained on the rollout brings the estimated growth of the two
families together, though our test for that was inconclusive, and it leaves
the Leech codes ahead in level. The Leech code \Tetra{} also plans better, by
5.7 points of success over GPTQ at the same rate after the same correction.
Figure~\ref{fig:frames} shows one episode where the difference is visible.

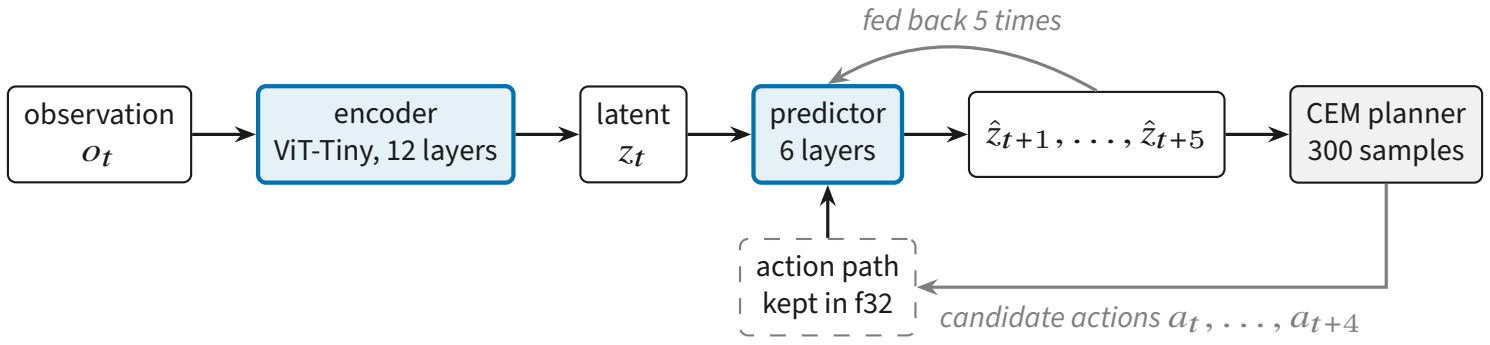
\begin{figure*}[t]
\centering
\begin{tikzpicture}[node distance=6pt and 12pt]
  \node[box] (obs) {observation\\$o_t$};
  \node[quant, right=of obs] (enc) {encoder\\ViT-Tiny, 12 layers};
  \node[box, right=of enc] (z) {latent\\$z_t$};
  \node[quant, right=of z] (pred) {predictor\\6 layers};
  \node[box, right=of pred] (zh) {$\hat z_{t+1},\dots,\hat z_{t+5}$};
  \node[box, right=of zh, fill=okInk!6] (cem) {CEM planner\\300 samples};
  \node[keep, below=10pt of pred] (act) {action path\\kept in f32};
  \draw[flow] (obs) -- (enc);
  \draw[flow] (enc) -- (z);
  \draw[flow] (z) -- (pred);
  \draw[flow] (pred) -- (zh);
  \draw[flow] (zh) -- (cem);
  \draw[flow] (act) -- (pred);
  \draw[flow, okGray] (zh.north) to[out=150,in=30] node[above, note]{fed back 5 times} (pred.north);
  \draw[flow, okGray] (cem.south) |- node[pos=0.75, below, note]{candidate actions $a_t,\dots,a_{t+4}$} (act.east);
\end{tikzpicture}
\caption{Where the quantization error enters. The two blue boxes hold the 96
quantized matrices, at about 2 bits per weight. The predictor is applied five
times per plan, each time to its own previous output, so its error compounds.
The goal image goes through the same quantized encoder.}
\label{fig:pipeline}
\end{figure*}

\section{Setup}

\paragraph{Model and task.} We use the public LeWM checkpoint for
PushT~\citep{lewm2026,pusht2023}. It has 18.0 million parameters: a ViT-Tiny
encoder of 12 layers and a 6-layer predictor conditioned on the action. The
planner is the one shipped with LeWM: cross-entropy method with 300 samples, 30
iterations and the top 30 kept, a horizon of 5 steps, replanning every 5 steps.
The goal is the dataset state 25 steps after the start. An episode succeeds if,
within 50 steps, the positions of the agent and the block are within 20 units
of the goal (one norm over the four coordinates, on a 512-unit board) and the
block angle is within 20 degrees.

\paragraph{What we quantize.} We quantize the 96 linear matrices of the
encoder and the predictor, which hold 81.8\,\% of the parameters
(Figure~\ref{fig:pipeline}). The action path, the projectors and the rest stay
in 32 bits. Every arm quantizes the same matrices with the same calibration
data, Hessians from 8,192 training windows taken layer by layer as in
GPTQ~\citep{gptq2023}.

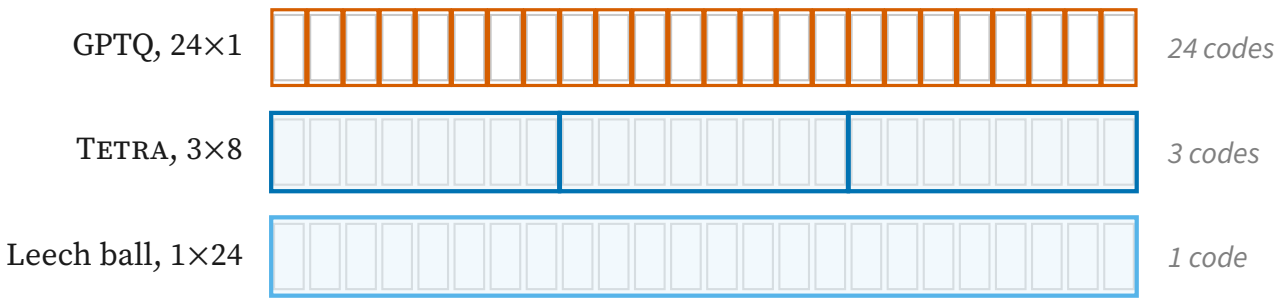
\begin{figure}[t]
\centering
\begin{tikzpicture}[x=0.094in, y=0.17in]
  \foreach \row/\lab/\col in {0/{GPTQ, 24$\times$1}/okVermillion, 1/{\Tetra, 3$\times$8}/okBlue, 2/{Leech ball, 1$\times$24}/okSky} {
    \node[anchor=east, font=\scriptsize] at (-0.4, -\row*1.6+0.5) {\lab};
    \foreach \i in {0,...,23} {
      \draw[okLight, fill=white] (\i, -\row*1.6) rectangle ++(0.82, 1);
    }
  }
  \foreach \i in {0,...,23} {\draw[okVermillion, semithick] (\i-0.06, -0.08) rectangle ++(0.94, 1.16);}
  \foreach \i in {0,8,16} {\draw[okBlue, thick, fill=okBlue!10, fill opacity=0.5] (\i-0.08, -1.6-0.1) rectangle ++(7.98, 1.2);}
  \draw[okSky, thick, fill=okSky!15, fill opacity=0.5] (-0.08, -3.2-0.1) rectangle ++(23.98, 1.2);
  \node[note, anchor=west] at (24.3, 0.5) {24 codes};
  \node[note, anchor=west] at (24.3, -1.1) {3 codes};
  \node[note, anchor=west] at (24.3, -2.7) {1 code};
\end{tikzpicture}
\caption{The three ways to cut a block of 24 weights. Each costs about 50 bits
per block. GPTQ rounds each weight alone. \Tetra{} codes three groups of 8
that one Golay codeword ties together, so they are not three independent
codes. The Leech ball codes all 24 at once.}
\label{fig:cuts}
\end{figure}

\paragraph{Three codes at the same rate.} All arms code blocks of 24 weights
and differ in how much of the block they code together (Figure~\ref{fig:cuts}).
The scalar arm is GPTQ as it ships, with one scale per group of 192 or 64
weights taken from the smallest and largest weight of the group.
The two Leech arms come from LLVQ~\citep{llvq2026}: a codeword of the Leech
lattice $\Lambda_{24}$ plus one gain per block, either from the whole ball of
radius 12 or from \Tetra{}, a codebook that splits the block into three Golay
octads to make decoding cheap on a GPU~\citep{tetra2026}. We keep both because
they answer different questions. The whole ball is the densest code and our
reference for quality, but we could not decode it fast on a GPU at the rate
it is stored. On language models its codes had to be unfolded at load into a
wider format, 4.8 bits per weight in memory~\citep{unfolding2026}. \Tetra{}
gives up a little accuracy to be read as stored, at 2.15 bits per
weight~\citep{tetra2026}, so it is the one a device would run. Table~\ref{tab:arms} gives the rates. Every arm is quantized three times, with three seeds for the
random rotation applied to the weights before coding. The rotation of a matrix
is drawn from the seed and the name of the matrix, so one seed rotates every
arm the same way. Every number below is a mean over the seeds.

\begin{table}[t]
\centering
\caption{The five arms. Rates are bits per quantized weight, all side
information included; the whole model adds the 18\,\% of parameters kept in
32 bits. The f32 checkpoint is 72.1\,MB; a 2-bit arm is 17.0\,MB (computed).}
\label{tab:arms}
\footnotesize\setlength{\tabcolsep}{4pt}
\begin{tabular*}{\columnwidth}{@{\extracolsep{\fill}}llrr@{}}
\toprule
 & & b/weight, & b/param, \\
arm & cut & quantized matrices & whole model \\
\midrule
\Tetra{} & 3$\times$8 lattice & 2.085 & 7.54 \\
Leech ball, radius 12 & 1$\times$24 lattice & 2.085 & 7.54 \\
GPTQ 2-bit, group 192 & 24$\times$1 scalar & 2.095 & 7.55 \\
GPTQ 2-bit, group 64 & 24$\times$1 scalar & 2.281 & 7.70 \\
GPTQ 3-bit, group 64 & 24$\times$1 scalar & 3.297 & 8.53 \\
\bottomrule
\end{tabular*}
\end{table}

\begin{figure*}[t]
\centering
\includegraphics[width=\textwidth]{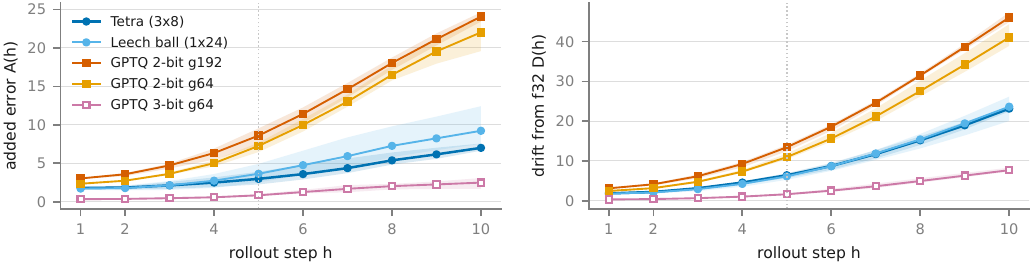}
\caption{Added error and drift along the rollout, before correction. Mean of
three quantization seeds, band from the lowest to the highest seed. The
3-bit GPTQ arm (open squares) starts far lower than any 2-bit arm. The dotted
line marks the planner's horizon.}
\label{fig:compound}
\end{figure*}

\begin{figure*}[t]
\centering
\includegraphics[width=\textwidth]{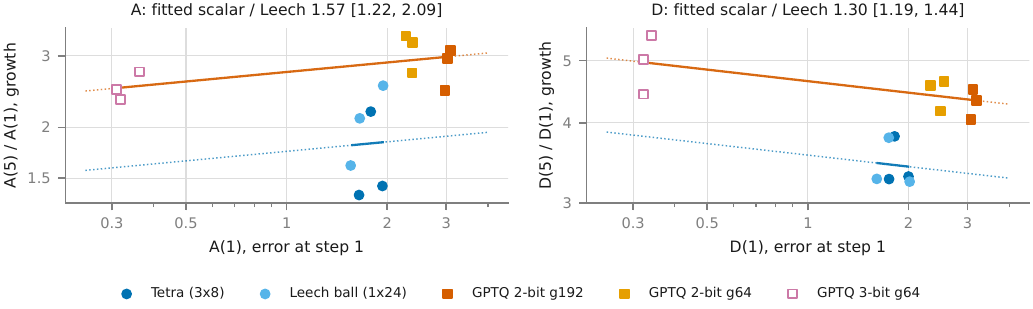}
\caption{Growth over five steps against the error at step 1, one point per
arm and seed. Lines: one fit with a shared slope and a separate offset for
each family, solid over the starting errors that family covers and dotted
beyond. The gap between the lines is the estimated effect of the family.}
\label{fig:growth}
\end{figure*}

\paragraph{Two error measures.} On 2,000 windows from 783 held-out episodes we
roll each quantized model forward from the same start and the same actions as
the f32 model, for $h = 1$ to 10 steps. Write $\hat z^{\,q}_h$ and
$\hat z^{\,\mathrm{f}}_h$ for the predictions of the quantized and the f32
model at step $h$, and $z_h$ for the true frame at that step, which the f32
encoder embeds for every arm. With means taken over the windows,
\[
A(h) = \overline{\lVert \hat z^{\,q}_h - z_h \rVert^2} - \overline{\lVert \hat z^{\,\mathrm{f}}_h - z_h \rVert^2},
\qquad
D(h) = \overline{\lVert \hat z^{\,q}_h - \hat z^{\,\mathrm{f}}_h \rVert^2}.
\]
The \emph{added error} $A$ says how much worse the model gets at its own task,
and the \emph{drift} $D$ how far it moves away from what the f32 model
predicts. Both are taken in the space where the planner computes its cost. The
planner looks 5 steps ahead, so we read both at $h = 5$.

\paragraph{The correction.} WM-Quant~\citep{wmquant2026} learns activation
ranges on the whole rollout, weighting later steps more. We adapt the idea to
weights only, with one scale per output row of each of the 96 matrices, trained for
600 Adam steps so that the quantized 5-step rollout matches the f32 one, with
step $t$ weighted by $t$. Each format already stores a 16-bit scale per row
(the Leech arms) or per group inside a row (GPTQ). The learned factor
multiplies that stored scale, so the correction adds no bits.

\paragraph{Protocol.} Each of the four experiments had a preregistration
committed and timestamped with OpenTimestamps before its first measurement,
with the decision rule, the controls and signed predictions. Intervals are 95\,\%
from a two-stage bootstrap with 2,000 resamples. The first stage draws
quantization seeds with replacement, and the same draw applies to every arm,
since a seed is the same rotation in every arm. The second stage draws whole
episodes, so the windows of one episode stay together, and it is again shared
across arms, which makes the contrasts paired. With only three seeds, the
first stage is coarse. The
planner's random numbers are reseeded from the episode and the plan index, so
every arm gets the same draws on the same episode.
Appendix~\ref{app:record} lists the four decisions and our predictions.

\section{Results}

\subsection{Before correction, the scalar error compounds faster}

Figure~\ref{fig:compound} shows the two measures along the rollout, before any
correction. At step 1, GPTQ g192 leaves 1.7 times the added error of
\Tetra{}. By step 5 the ratio is 2.9, and by step 10 it is 3.4. The two Leech
arms stay together, and so do the two 2-bit scalar arms.

A bigger error at step 1 could simply grow into a bigger error at step 5, so
the comparison has to hold the starting error fixed. We do that two ways.
First, a 3-bit GPTQ arm starts 5.4 times lower than \Tetra{} in added error,
and it still grows faster on each of the three seeds. Second, we fit the growth
$M(5)/M(1)$ of the 15 runs against the starting error $M(1)$, on log scales,
with one slope for all runs and one offset for the scalar family
(Figure~\ref{fig:growth}). Once the starting error is adjusted for in this
way, the estimated growth of the scalar family is 1.57 times that of the Leech
family in added error [1.22, 2.09] and 1.30 times in drift [1.19, 1.44]. This
is an estimate from a fit on 15 points. We did not measure the growth at
matched error, because the arms do not start at the same error, and the fit
assumes that the two families share a slope. Within a family, the starting
error barely changes the
growth (fitted slope $+0.08$ on $A$, $-0.06$ on $D$), so the growth depends on
the family more than on the size of the error.

After the fact, we refitted with one arm left out at a time. This check was
not preregistered. The estimate stays between 1.39 and 1.76 on added error and
between 1.29 and 1.35 on drift. It leans most on the 3-bit arm, the only one
that starts low. Without that arm, the classical interval on added error
widens to [0.89, 2.87] and includes 1. On drift it stays above 1, at
[1.11, 1.66].

\subsection{A rollout correction closes the estimated growth gap, not the level gap}

\begin{figure*}[t]
\centering
\includegraphics[width=\textwidth]{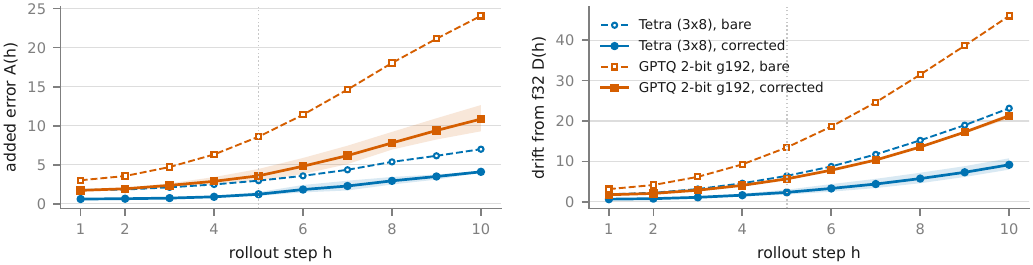}
\caption{The same correction applied to \Tetra{} and GPTQ g192 (solid) against
the uncorrected models (dashed). Bands span the three seeds of the corrected
models.}
\label{fig:correction}
\end{figure*}

The obvious objection is that GPTQ was never asked to care about the rollout.
We give both families the same correction (Figure~\ref{fig:correction}). It
works on both. On GPTQ g192 it divides the drift at step 5 by 2.4, and it
flattens its growth. After correction, the estimated ratio between the growth
of the two families is 0.99 on $A$ and 0.94 on $D$. On \Tetra{} the correction
mostly lowers the level, by about 3 times at step 1, and leaves the growth as
it was. The faster growth of the scalar code looks like something a correction
can fix. We do not claim it as settled. Our decision rule for this experiment
returned ``not settled'', because 3.6\,\% of the bootstrap resamples could not
be fitted against a ceiling of 1\,\%. All of them come from one corrected
3-bit seed whose added error is close to zero. On drift alone, all 2,000
resamples fit.

What the correction does not close is the level. At step 5, corrected GPTQ
g192 still leaves 2.9 times the added error and 2.4 times the drift of
corrected \Tetra{}.

\subsection{The Leech codes plan better than GPTQ at the same rate}

\begin{figure*}[t]
\centering
\includegraphics[width=\textwidth]{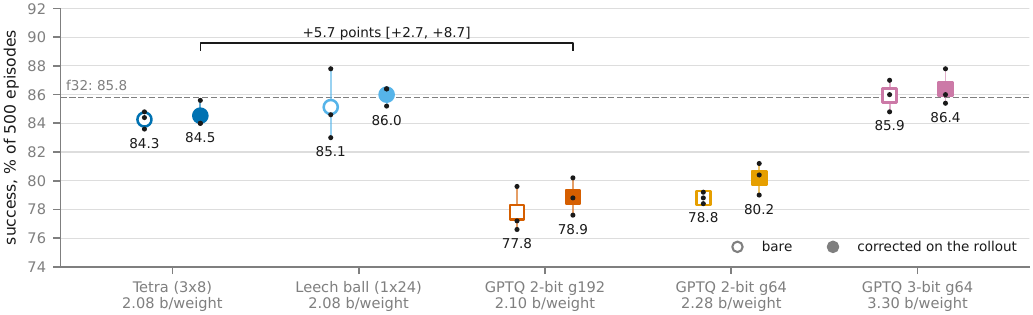}
\caption{Planning success on 500 PushT episodes. Large markers are means over
three quantization seeds, small dots are the seeds; open is uncorrected,
filled is corrected. The dashed line is the f32 model on the same episodes.
The bracket is the preregistered contrast with its 95\,\% interval.}
\label{fig:success}
\end{figure*}

Latent error is a proxy, so we also ran
the planner on 500 held-out episodes for every arm, seed and correction state,
30 runs in all, with the same starts and goals as the f32 model
(Figure~\ref{fig:success}, Table~\ref{tab:contrast}).

\begin{table}[t]
\centering
\caption{Paired differences in success, in points, with 95\,\% intervals. The
first row is the preregistered test.}
\label{tab:contrast}
\footnotesize\setlength{\tabcolsep}{3pt}
\begin{tabular*}{\columnwidth}{@{\extracolsep{\fill}}lrr@{}}
\toprule
contrast & bare & corrected \\
\midrule
\Tetra{} $-$ GPTQ 2-bit g192 & $+6.5$ \;[$+3.1$, $+9.7$] & $+5.7$ \;[$+2.7$, $+8.7$] \\
Leech ball $-$ GPTQ 2-bit g64 & $+6.3$ \;[$+3.1$, $+9.6$] & $+5.8$ \;[$+3.2$, $+8.5$] \\
GPTQ 3-bit g64 $-$ \Tetra{} & $+1.7$ \;[$-1.0$, $+4.3$] & $+1.9$ \;[$-0.9$, $+4.7$] \\
\bottomrule
\end{tabular*}
\end{table}

At the same rate, \Tetra{} succeeds 6.5 points more often than GPTQ without
correction and 5.7 points more often with it. The correction moves no arm by
more than 1.4 points, and none of those moves is separated from zero. The
two Leech arms land within 1.5 points of the f32 model. We did not test
whether they match it. GPTQ at 3 bits scores 86.4\,\% after correction against
84.5\,\% for \Tetra{} at 2 bits. The paired difference, 1.9 points
[$-0.9$, $+4.7$], is not separated from zero. That does not make the two
equal, since the interval leaves room for a lead of almost 5 points for the
3-bit code.

\subsection{Within one arm, less error does not mean more success}\label{sec:within}

\begin{figure*}[t]
\centering
\includegraphics[width=\textwidth]{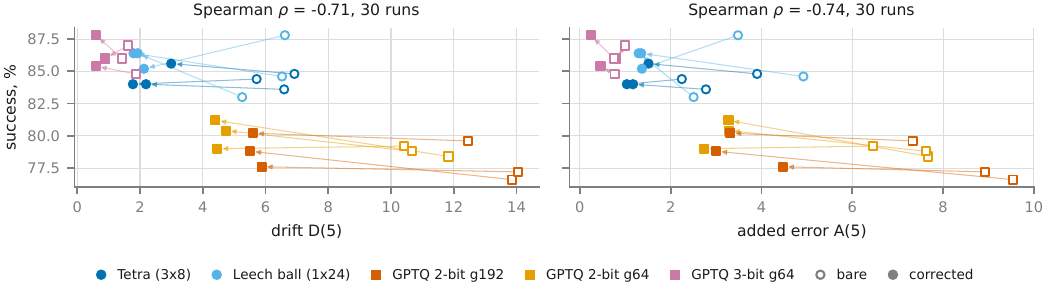}
\caption{Planning success against latent error at step 5, one point per run.
Open markers are uncorrected, filled markers corrected, and an arrow joins
the two states of the same arm and seed. Correction moves each run far to the
left and barely up.}
\label{fig:scatter}
\end{figure*}

Across the 30 runs, more error at step 5 goes with less success. Spearman's
$\rho$ is $-0.71$ for drift and $-0.74$ for added error
(Figure~\ref{fig:scatter}). The 30 runs share episodes, seeds and arms, so
they are not 30 independent points and $\rho$ describes the cloud without
testing anything. The correlation comes from the families. Inside one arm,
the correction cuts the drift at step 5 by 1.8 to 3.6 times, and success
barely moves. Some of that cut is expected, because the correction is trained
to lower the drift over 5 steps, on other windows. Corrected GPTQ g192 even
drifts slightly less than uncorrected \Tetra{} (ratio 0.88 at step 5) and
still succeeds 5.4 points less often. This suggests that squared latent
distance misses part of what the planner needs. We report it as an
observation, because the preregistration listed this analysis as descriptive
and tested no hypothesis on it. It agrees with the finding that one-step error
does not predict planning sensitivity~\citep{planrecovery2026}.

\section{Related work}

WM-Quant~\citep{wmquant2026} quantizes LeWM and DINO-WM with scalar
quantizers on weights and activations at 3 and 4 bits, keeps the action path
in floating point and learns rollout-aware activation ranges. Our correction
borrows its rollout loss. Fu et al.~\citep{wmempirical2026} study scalar
quantizers on DINO-WM from 3 to 8 bits and follow the error across planning
iterations. Li et al.~\citep{planrecovery2026} quantize several latent world
models including LeWM, mostly at 4 bits, and show that one-step error is a
poor predictor of planning loss. None of them compares a vector or lattice code
with a scalar one, and none goes to 2 bits on weights alone. On the code side,
LLVQ~\citep{llvq2026} introduced Leech lattice quantization for language
models. Our earlier work served its codes by unfolding them in
memory~\citep{unfolding2026}, and \Tetra{}~\citep{tetra2026} removed that
cost. All three were measured on next-token prediction, where errors are not
fed back.

\section{Limitations}

We tested one model on one task, from a single training run. PushT is simple,
and the f32 model succeeds 85.8\,\% here against 96\,\% on the 50 episodes of
the original paper. The sample of start states explains most of the
difference. On the paper's own 50 start states our pipeline succeeds 46 times,
or 92\,\%. The two episodes still missing may be chance or a difference
between pipelines that we did not find. All comparisons are internal to our
500 episodes.

Only weights are quantized, and 18\,\% of the parameters stay in 32 bits, so
the whole model is at 7.5 bits per parameter. Stored in 16 bits, that
remainder would bring the whole model to 4.6 bits per parameter, and in 8 bits
to 3.2 (computed). We have not measured what that does to planning. We also
evaluate every quantized model as a dense 32-bit copy of its decoded weights.
The 17\,MB of Table~\ref{tab:arms} is computed, and we measure neither speed
nor memory on a device, although cheap decoding is the reason \Tetra{} exists.

The scalar baseline is GPTQ with its default settings. Each group takes its
scale from its smallest and largest weight, with no search for a better
clipping range. At 2 bits such a search can help a scalar quantizer, so a
tuned baseline might narrow the gap. We tested one lattice. Nothing here says
whether another lattice, $E_8$ for instance, or a learned vector codebook
would do the same. ``Leech code against scalar'' is also confounded with
``LLVQ pipeline against GPTQ with group scales'', because the two families
differ in how they store scales too. We tested one parametrization of the
correction, and one designed for Leech codes might widen or close the gap. We
always quantize the encoder and the predictor together, so we cannot say which
of the two carries the difference.

Our two error measures leave things out. They are taken on the action
sequences recorded in the dataset, which come from an expert, while the
planner scores sequences it draws at random. During planning the goal image
goes through the quantized encoder, but both measures compare against frames
embedded by the f32 encoder, so the error on the goal is in neither. We also
do not measure the mechanism behind the difference between families. Our guess
is that scalar error stays aligned with the grid axes and adds up in the same
directions from step to step, while the error of a Leech code is closer to
isotropic. It is only a guess, and the random rotation applied before coding,
which already spreads the scalar error over the original coordinates, weakens
it.

Planning carries two kinds of noise that our intervals do not cover. Every run
uses the same planner seed. On the f32 model, two planner seeds disagree on
the outcome of 11.4\,\% of the episodes, so our paired differences hold for
one draw of the planner's random numbers. The Apple GPU is also not
bit-identical between replays. When we replayed 58 episodes of one GPTQ model,
11 produced different actions and all 58 ended the same way. Each number here
comes from a single run.

The observation of Section~\ref{sec:within} needs its own test, to find which
measure of latent error, if any, predicts planning success within an arm. One
candidate is how well a quantized model keeps the f32 model's ranking of the
plans the planner compares. Another is the error along the directions the
planner explores. We leave this to future work.

\begin{table*}[t]
\centering
\caption{The row each decision rule returned, beside the row we predicted.}
\label{tab:record}
\small
\begin{tabular}{@{}>{\raggedright\arraybackslash}p{0.7in}>{\raggedright\arraybackslash}p{2.25in}>{\raggedright\arraybackslash}p{1.3in}>{\raggedright\arraybackslash}p{2.25in}@{}}
\toprule
experiment & question & predicted & returned \\
\midrule
LEWM-G & \Tetra{} against the Leech ball, latent error and success &
no row; error ratio 1.10 & not settled on error; success void (f32 control 0.2 points under
its floor) \\
LEWM-C & does scalar error grow faster at equal step-1 error? & not settled &
yes, on both measures \\
LEWM-R & does a rollout correction change that? & no change in growth & not settled
(3.6\,\% of resamples unfittable); described: the growth gap closes \\
LEWM-P & does \Tetra{} keep its planning lead after correction? & not
settled, ``yes'' second & yes: $+5.7$ [$+2.7$, $+8.7$] \\
\bottomrule
\end{tabular}
\end{table*}

\section{Conclusion}

On one model and one task, the code used to quantize the weights changes how
well the model plans. At about 2 bits per weight, the two Leech codes leave
less latent error
at the planner's horizon than scalar GPTQ at the same rate, before and after a
correction trained on the rollout, and \Tetra{} plans 5.7 points better.
Whether the scalar error also grows faster is clear before correction and open
after it. What we did not expect is that cutting the latent error by half or
more inside an arm buys almost no planning success. Squared latent distance
does not fully measure what a planner needs from a compressed world model, and
we do not yet know which measure does.

\section{Availability}

Code, the four preregistrations with their OpenTimestamps proofs, the
measurement logs and the raw reports are in the repository on the title page.
The figures are generated from the raw reports by a script in the same
repository. Every experiment ran on one Apple M3 Max laptop.

\bibliographystyle{plainnat}
\bibliography{refs}

\begin{thebibliography}{10}
\providecommand{\natexlab}[1]{#1}
\providecommand{\url}[1]{\texttt{#1}}
\expandafter\ifx\csname urlstyle\endcsname\relax
  \providecommand{\doi}[1]{doi: #1}\else
  \providecommand{\doi}{doi: \begingroup \urlstyle{rm}\Url}\fi

\bibitem[Chi et~al.(2023)Chi, Xu, Feng, Cousineau, Du, Burchfiel, and
  Song]{pusht2023}
Cheng Chi, Zhenjia Xu, Siyuan Feng, Eric Cousineau, Yilun Du, Benjamin
  Burchfiel, and Shuran Song.
\newblock Diffusion policy: Visuomotor policy learning via action diffusion.
\newblock In \emph{Robotics: Science and Systems (RSS)}, 2023.

\bibitem[Conway and Sloane(1999)]{conway1999sphere}
John~H. Conway and Neil J.~A. Sloane.
\newblock \emph{Sphere Packings, Lattices and Groups}.
\newblock Springer, 3rd edition, 1999.

\bibitem[Frantar et~al.(2023)Frantar, Ashkboos, Hoefler, and
  Alistarh]{gptq2023}
Elias Frantar, Saleh Ashkboos, Torsten Hoefler, and Dan Alistarh.
\newblock {GPTQ}: Accurate post-training quantization for generative
  pre-trained transformers.
\newblock In \emph{International Conference on Learning Representations
  (ICLR)}, 2023.

\bibitem[Fu et~al.(2026)Fu, Zhao, Han, Zhou, Chen, and Wang]{wmempirical2026}
Zhongqian Fu, Tianyi Zhao, Kai Han, Hang Zhou, Xinghao Chen, and Yunhe Wang.
\newblock An empirical study of world model quantization.
\newblock \emph{arXiv preprint arXiv:2602.02110}, 2026.

\bibitem[Hammer et~al.(2026)Hammer, Heuer, Krishna, Grenier, and
  Zand]{wmquant2026}
William Hammer, Andrew Heuer, Nikhil Krishna, Matthew Grenier, and Ramtin Zand.
\newblock {WM-Quant}: Rollout-aware post-training quantization for {JEPA}-style
  world models.
\newblock \emph{arXiv preprint arXiv:2611.21882}, 2026.

\bibitem[Li et~al.(2026)Li, Wang, Liu, Jia, Liu, Ren, and
  Wang]{planrecovery2026}
Chunzheng Li, Jin Wang, Siao Liu, Zesheng Jia, Daqi Liu, Dongchun Ren, and
  Jianping Wang.
\newblock Rethinking planning recovery in quantized latent world models.
\newblock \emph{arXiv preprint arXiv:2611.40265}, 2026.

\bibitem[Maes et~al.(2026)Maes, Le~Lidec, Scieur, LeCun, and
  Balestriero]{lewm2026}
Lucas Maes, Quentin Le~Lidec, Damien Scieur, Yann LeCun, and Randall
  Balestriero.
\newblock {LeWorldModel}: Stable end-to-end joint-embedding predictive
  architecture from pixels.
\newblock \emph{arXiv preprint arXiv:2603.19312}, 2026.

\bibitem[Malandrino(2026{\natexlab{a}})]{tetra2026}
Pier-Jean Malandrino.
\newblock Tetra: Serving {Leech}-lattice quantized {LLMs} at 2.7 bits per
  parameter.
\newblock \emph{arXiv preprint arXiv:2609.35465}, 2026{\natexlab{a}}.

\bibitem[Malandrino(2026{\natexlab{b}})]{unfolding2026}
Pier-Jean Malandrino.
\newblock Unfolding the {Leech} lattice: Fused multi-shell decoding and {VRAM}
  layouts for 2-bit {LLM} weights.
\newblock \emph{arXiv preprint arXiv:2609.02652}, 2026{\natexlab{b}}.

\bibitem[van~der Ouderaa et~al.(2026)van~der Ouderaa, van Baalen, Whatmough,
  and Nagel]{llvq2026}
Tycho F.~A. van~der Ouderaa, Mart van Baalen, Paul Whatmough, and Markus Nagel.
\newblock Leech lattice vector quantization for efficient {LLM} compression.
\newblock \emph{arXiv preprint arXiv:2603.11021}, 2026.

\end{thebibliography}

\appendix
\section{Record of decisions and predictions}
\label{app:record}

Each experiment had a decision table fixed before measurement. We report the
row the rule returned, even when it is ``not settled'', and the row we
predicted (Table~\ref{tab:record}).

In LEWM-P, all eight numeric predictions fell inside their 90\,\% intervals.
The row did not, because we expected the correction to
lift GPTQ by about 4 points and it lifted it by 1.1. In LEWM-C we predicted
too little power and the effect passed the rule. In LEWM-R we predicted the
correction would leave the growth gap in place, after misreading a pilot, and
four of nine numeric predictions fell outside their intervals.

\end{document}